\documentclass[10pt,twocolumn,letterpaper]{article}

\usepackage[pagenumbers]{cvpr}

\usepackage{cuted}

\usepackage{currfile}

\usepackage{caption}

\newcommand{\method}{TERN\xspace}

\definecolor{cvprblue}{rgb}{0.21,0.49,0.74}
\usepackage[pagebackref,breaklinks,colorlinks,allcolors=cvprblue]{hyperref}

\def\confName{CVPR}
\def\confYear{2027}

\title{TERN: Training-Free, Interaction-Efficient Reasoning and Execution for Agentic Navigation}

\author{Yuhan Xiao$^{1,2}$, Kangjie Zhou$^{2}$, Chenghao Shi$^{1}$, Hui Zhang$^{1}$, Changxi Cheng$^{2}$,\\
Zhaosheng Wang$^{2}$, Wei Shan$^{2}$, Maoqing Yao$^{2}$, Huimin Lu$^{1}$\\
$^{1}$National University of Defense Technology \quad $^{2}$AGIBOT\\
\small Project page: \url{https://genie-universal-algorithm.github.io/TERN/}
}

\begin{document}
\makeatletter
\g@addto@macro\@maketitle{\vspace*{-22pt}
\begin{minipage}{\textwidth}
\centering
\resizebox{0.96\linewidth}{!}{%
\setlength{\unitlength}{1bp}%
\begin{picture}(462.672,227.808)
\put(0,0){\includegraphics[width=462.672bp]{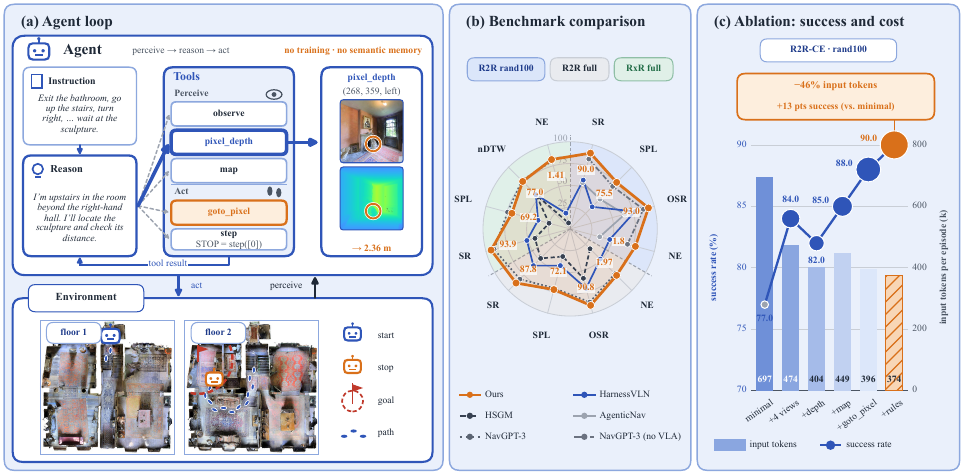}}
\put(232,35.4){\color[RGB]{234,240,251}\rule{24bp}{7bp}}
\put(232.85,37.2){\makebox(0,0)[lb]{\normalfont\fontsize{5}{6}\selectfont TERN}}
\end{picture}%
}
\captionsetup{hypcap=false}
\captionof{figure}{\textbf{Efficient agentic navigation through semantic reasoning and geometric execution.}
(a) A single vision-language model controls sensing and motion through tools.
(b) TERN achieves state-of-the-art performance among the compared methods on all three evaluation splits (R2R-CE rand100, R2R-CE full val-unseen, and RxR-CE full val-unseen).
(c) With a fixed model and harness, TERN with navigation advice reaches 90\% success with 46\% fewer input tokens than the minimal interface (\cref{tab:ladder}).}
\label{fig:teaser}
\end{minipage}
\par\vspace{12pt}
}
\makeatother
\maketitle
\begin{abstract}
Training-free agentic vision-language navigation often requires repeated interactions between the model and the environment to translate instruction-level decisions into low-level motion, incurring substantial token overhead.
To reduce this overhead, we introduce an agentic navigation system that decouples semantic reasoning from geometric execution, using a single general-purpose vision-language model without additional learned components.
By combining multi-view observation with image-space target selection, the interface enables the model to gather surrounding context in a single interaction and express navigation intent through visible destinations  without detection, segmentation, or waypoint-prediction networks. A low-level executor grounds these targets into feasible navigable motion using geometry information, while the model retains control over observation timing, target selection, discrete adjustments, and stopping.
TERN achieves success rates of 87.8\% and 93.9\% on the full R2R-CE and RxR-CE val-unseen splits, respectively, surpassing the strongest baseline by 6.3 and 3.5 percentage points.
In controlled ablations on R2R-CE rand100, the full interface increases success from 77\% to 88\% while reducing tool calls by 62\% and input tokens by 43\% relative to the minimal interface.
These results demonstrate efficient agentic navigation through direct visual target selection and geometric execution, without auxiliary learned perception modules.
\end{abstract}

\section{Introduction}
\label{sec:intro}

Vision-and-language navigation (VLN) connects instructions to visual landmarks, routes, and physical actions~\cite{anderson2018vln,krantz2020vlnce}. Recent work shows that general-purpose vision-language models (VLMs) can perform VLN without navigation-specific training, either within structured navigation workflows~\cite{zhou2024navgpt,chen2024mapgpt,chen2026harnessvln} or through direct observe--act loops~\cite{zhou2026mip}.
These agents, however, must repeatedly convert semantic decisions into low-level actions. Each interaction may require a new observation, a short movement, and another round of visual reasoning, increasing both the interaction burden and the context processed by the model.

This raises a practical agent-design question: \emph{which decisions require semantic reasoning, and which operations can be delegated to geometric execution?}
The model must identify instruction-relevant landmarks, choose a destination, decide how much additional evidence to gather, and determine when it has arrived.
The interface can instead provide broader observations and execute the geometric motion between the current pose and a model-selected visible target.
The goal is therefore not to replace semantic reasoning with a fixed navigation policy, but to expose a higher-level action interface that lets the agent choose the appropriate sensing and execution granularity.

We introduce \method{}, a training-free navigation agent built around this principle.
 A single frozen, general-purpose VLM is the only learned decision module: it controls observation timing, target selection, execution mode, and STOP. The agent can request four surrounding views in one interaction and can choose between ordinary discrete actions and target-directed motion. For the latter, the model expresses its local navigation intent as a pixel in a camera view. A geometry-based executor grounds this pixel with depth and the simulator's navigation mesh and follows the resulting route. No detector, segmenter, waypoint predictor, or navigation policy is trained for \method{}.
This division of work lets the model make semantic decisions at a coarser interaction granularity while geometric tools execute the selected motion.

Experiments on R2R-CE and RxR-CE demonstrate the navigation performance and interaction efficiency of \method{}.
The agent achieves success rates of 90.0\% on R2R-CE rand100, 87.8\% on R2R-CE val-unseen, and 93.9\% on RxR-CE val-unseen.
On R2R-CE rand100, the full configuration with navigation advice also reduces input token consumption by 46\% relative to the minimal interface using the same model and agent harness (\cref{fig:teaser}c).

Our contributions are:
\begin{itemize}
  \item We introduce TERN, a training-free navigation agent that achieves state-of-the-art success rates on R2R-CE and RxR-CE with a single frozen, general-purpose VLM without auxiliary learned perception modules, waypoint predictors, or navigation policies.
  \item We propose a pixel-goal interface that decouples semantic reasoning from geometric execution. The VLM expresses local navigation intent as an image-space target, which a geometry-based executor grounds into navigable motion. Together with multi-view sensing, this interface enables target-level execution while preserving agent control over observation, action selection, and stopping.
  \item We conduct systematic evaluations across models, harnesses, and navigation benchmarks to assess navigation performance and interaction efficiency. With the model and harness held fixed on R2R-CE rand100, TERN improves success from 77\% to 88\% while reducing tool calls by 62\% and input tokens by 43\%. We further demonstrate the interface on a physical robot using LIO-based online mapping and geometric motion planning.
\end{itemize}

\section{Related Work}
\label{sec:related}

\noindent\textbf{Learning to navigate from language.}
Instruction-following navigation was introduced on environment graphs~\cite{anderson2018vln} and extended to continuous environments~\cite{krantz2020vlnce}.
Learned approaches include graph-based planning~\cite{chen2022duet}, video-based policies~\cite{zhang2024navid,zhang2025uninavid,streamvln2026}, and language-model policies trained across navigation tasks~\cite{zheng2024navillm}.
Recent work further studies geometry-aware representations~\cite{gavln2026} and navigation models designed for use within agentic systems~\cite{qwenrobotnav2026}.
These approaches develop navigation ability through task-specific training.
We instead hold the general-purpose model fixed and study the sensing and execution operations exposed to it.
Here, training-free means that we train neither the navigation agent nor an additional waypoint predictor; it does not imply an absence of pretrained models or geometric infrastructure.

\vspace{.3em}
\noindent\textbf{Training-free navigation systems.}
NavGPT studies reasoning over textual observation descriptions with a frozen language model~\cite{zhou2024navgpt}, while MapGPT supplies map information for route planning~\cite{chen2024mapgpt}.
HarnessVLN combines event memory, a spatiotemporal graph, and stop validation around a model planner~\cite{chen2026harnessvln}.
AgenticNav explicitly studies navigation as a tool-calling harness~\cite{li2026agenticnav}, and SuperNav uses a general-purpose multimodal model for task interpretation and decisions~\cite{supernav2026}.
Related embodied systems investigate spatial memory~\cite{holoagent2026} and frontier-based exploration for object-goal navigation~\cite{yokoyama2024vlfm,drivenav2026}.
Tool use and the separation of high-level reasoning from motion are thus established ideas.
Our focus is the effect of observation and action granularity within one model--harness pairing, with semantic decisions and STOP left to the model.
The costmap maintains geometric state, but we add no separate semantic memory or stop validator.

\vspace{.3em}
\noindent\textbf{Agentic control and interface design.}
ReAct interleaves reasoning and acting over an interaction history~\cite{yao2023react}, and Voyager studies language-model-driven interaction in an embodied environment~\cite{wang2023voyager}.
MIP is the closest point of departure: it exposes monocular RGB observations and discrete actions to general-purpose agent harnesses and demonstrates navigation without a learned navigation policy~\cite{zhou2026mip}.
Its hybrid experiment also investigates a trained waypoint tool, with effects that depend on the model and the mode of tool use.
NavGPT-3~\cite{zhou2026navgpt3} connects a general-purpose planner to a navigation-trained VLA through a hierarchical runtime, and also evaluates a tools-only configuration without the VLA.
We extend this interface question to training-free pixel-goal execution and multi-view sensing, using depth queries and costmap access as additional configurations.
Our analysis reports tool calls and token usage alongside navigation metrics, allowing reductions in model interaction to be distinguished from improvements in physical path efficiency.

\section{TERN: Decoupling Semantic Reasoning and Geometric Execution}
\label{sec:method}

\subsection{Agent control and interface granularity}
\label{sec:loop}
Given an instruction $x$, TERN uses a frozen vision-language model that chooses a tool $a_t$ and its arguments $\boldsymbol{\theta}_t$ from the interaction history $h_t$:
\begin{equation}
  (a_t,\boldsymbol{\theta}_t) \sim
  \pi_{\mathrm{VLM}}(\cdot\mid x,h_t).
  \label{eq:semantic-policy}
\end{equation}
The selected tool executes the operation and returns feedback:
\begin{equation}
  (y_t,s_{t+1}) = \mathcal{E}_{a_t}(s_t;\boldsymbol{\theta}_t),
  \label{eq:tool-execution}
\end{equation}
where $s_t$ comprises the environment and geometric tool state, and $y_t$ contains the returned images or values.
The model accesses this state through tool feedback recorded in $h_t$; each episode starts a fresh history.
The tool choice spans observation, geometric queries, motion, and STOP, leaving both information acquisition and task completion under model control.
Equations~\eqref{eq:semantic-policy}--\eqref{eq:tool-execution} separate instruction-dependent decisions from the execution of the selected operation.
We add no separate semantic memory, route-selection workflow, or stop validator.
The conversation retains the interaction history, and the costmap tool maintains geometric state.

\begin{figure*}[t]
\centering
\resizebox{\linewidth}{!}{%
\setlength{\unitlength}{1bp}%
\begin{picture}(504,339.696)
\put(0,0){\includegraphics[width=504bp]{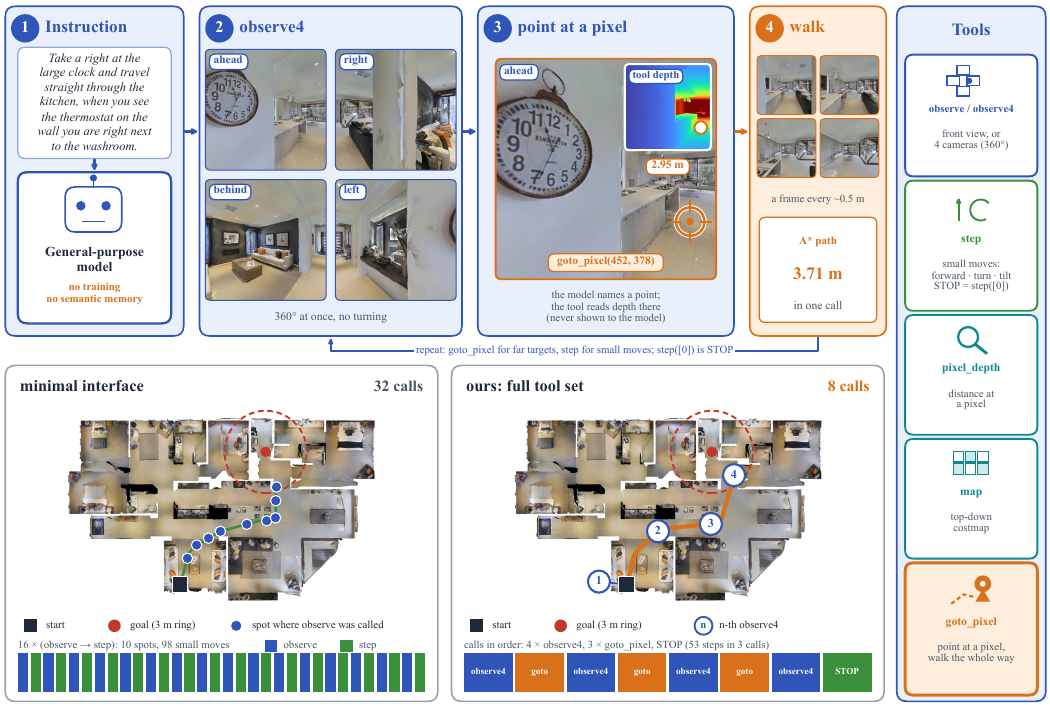}}
\put(223,149.5){\color{white}\rule{77bp}{10bp}}
\put(223.78,151.9){\makebox(0,0)[lb]{\normalfont\bfseries\fontsize{7.5}{9}\selectfont TERN: full tool set}}
\end{picture}%
}
\captionsetup{hypcap=false}
\caption{
\textbf{TERN tools and an example episode.}
\emph{Top:} the model observes with \texttt{observe4} and selects a floor pixel; \texttt{goto\_pixel} grounds it with depth and executes an A$^*$ route on the navigation mesh through incremental pose updates in one call (\cref{sec:tools}).
\emph{Bottom:} the same episode with the minimal interface (32 calls, 98 moves) and full interface (8 calls). Dots mark 16 \texttt{observe} calls at 10 locations; numbered circles mark four \texttt{observe4} calls; bars show call order.
Depth is used by the executor and is not shown to the model. Top-down renderings omit the ceiling.
}
\captionsetup{hypcap=true}
\label{fig:\currfilebase}%
\end{figure*}

The interface exposes two complementary forms of motion control.
With \texttt{step}, the model specifies a sequence of discrete actions.
With \texttt{goto\_pixel}, it specifies a visible target and delegates the intervening motion to a geometric executor.
Both remain available in the full interface, so the model chooses the execution granularity.
Similarly, a single front view and a four-camera observation differ in how much surrounding visual information is acquired per call.
Depth queries and map access primarily change the geometric information available for decisions.
This distinction between acquiring information and delegating execution motivates the configurations in \cref{sec:ladder_def}.

\subsection{Perception and execution tools}
\label{sec:tools}
\noindent\textbf{Visual observation.}
\texttt{observe} returns a front-facing RGB image.
\texttt{observe4} returns four 90$^\circ$ views covering 360$^\circ$, each at 512$\times$512 resolution.
Observation calls do not advance the movement budget, but their calls and returned images contribute to interaction cost.

\noindent\textbf{Discrete control.}
\texttt{step} executes a sequence drawn from STOP, forward motion of $0.25$\,m, and left or right turns of $15^\circ$.
A call may contain multiple actions; therefore, a tool call is not equivalent to a physical movement or a model turn.

\noindent\textbf{Geometric queries.}
\texttt{pixel\_depth}$(u,v,\mathrm{view})$ returns the depth at a selected image pixel and the corresponding world coordinates. The view argument selects a ring camera and defaults to the front view; the query does not return a surface-category label.
\texttt{map} returns a north-up top-down costmap of the observed region, together with the traversed route and current pose.
Neither query consumes the movement budget.
Depth images are not directly shown to the model.

\noindent\textbf{Pixel-goal execution.}
For \texttt{goto\_pixel}$(u,v,\mathrm{view})$, the model selects a pixel $\mathbf p_t=(u_t,v_t)$ in camera view $c_t$.
For a valid selection, the executor converts this image-space intent into a route:
\begin{equation}
  \begin{aligned}
    \mathbf q_t &= \mathcal{B}(\mathbf p_t;D_t^{c_t},P_t^{c_t}),\\
    \mathbf g_t &= \mathcal{G}(\mathbf q_t;D_t^{c_t},P_t^{c_t},\mathcal N),\\
    \tau_t &= \operatorname{Plan}_{\mathcal N}(\mathbf r_t,\mathbf g_t).
  \end{aligned}
  \label{eq:pixel-execution}
\end{equation}
Here, $\mathcal B$ back-projects the pixel to a world-space surface point $\mathbf q_t$ using depth $D_t^{c_t}$ and camera parameters $P_t^{c_t}$ (intrinsics and pose).
The grounding operator $\mathcal G$ uses local surface geometry and a navigable representation $\mathcal N$ to obtain a motion target $\mathbf g_t$.
In simulation, $\mathcal N$ is the scene navigation mesh: a floor selection is snapped to the mesh, an obstacle selection is mapped to nearby free floor in front of it, and a ceiling selection is rejected.
On the physical robot, $\mathcal N$ is an online costmap built from LiDAR observations.
Thus, the selected surface point $\mathbf q_t$ and the motion target $\mathbf g_t$ need not coincide.
An A$^*$ shortest-path query on $\mathcal N$ supplies the route $\tau_t$ from the current agent position $\mathbf r_t$ to $\mathbf g_t$.
The simulator executes this route by updating the agent's position at approximately $0.25$\,m intervals and orienting it along the path, with frames returned approximately every $0.5$\,m.
Each positional increment is counted as one movement step; heading updates are not issued as discrete turn actions.
This execution model uses direct pose updates; \texttt{step} instead executes discrete turn and forward commands.
The model selects the instruction-relevant target and determines task completion; the executor implements motion to that selection.
The projection and planner require no navigation-specific training or learned waypoint predictor.

\noindent\textbf{Information available to the system.}
The interface provides pose (odom), depth queries, and a geometric map through tools.
In simulation, these use simulator pose and depth; the observed costmap summarizes observations, while the scene navigation mesh supports motion planning.
On the physical robot, LiDAR--inertial odometry (LIO) estimates pose and builds the map online, from which the navigation costmap is constructed.
Pixel-depth queries use range values from LiDAR points projected into the camera image, and A$^*$ plans routes on the online costmap.
The model selects visual targets and decides when to stop in both settings, without receiving the ground-truth goal position.
\Cref{sec:real} presents the physical deployment.

\subsection{Interface ladder and prompt variants}
\label{sec:ladder_def}
\Cref{tab:ladder} summarizes the cumulative interface configurations alongside their navigation performance and interaction cost.
The starting point matches the minimal sensing and action specification of MIP~\cite{zhou2026mip}: one RGB camera, four actions, and no odometry.
This correspondence concerns the interface, not every detail of the original evaluation runtime.
The ladder focuses on surrounding views, depth queries, a costmap, and pixel-goal execution.
All four-view configurations provide pose feedback (odom) for mapping and geometric execution; pose is not described in the prompt.

The configurations also specify tool descriptions in the prompt.
The \texttt{map} tool is registered in all four-camera configurations, although its description is added to the prompt only at the designated map row.
It was not called in earlier rows, but registration may still affect the model's context.
The ladder therefore measures cumulative configuration changes, including their prompt descriptions; adjacent contrasts are conditional on earlier additions.

The \emph{short} prompt supplies tool descriptions and generic operating rules: the 500-action budget, the 3\,m success threshold, the irreversibility of STOP, and autonomous operation.
The \emph{long} prompt additionally gives navigation advice about route landmarks, stopping, taking small steps near the goal, and tool selection.
Long-prompt length varies with the interface, from approximately 1.3k characters for the minimal configuration to 7.9k for the full one.
We use the short-prompt protocol throughout the ladder and compare both prompts at the full configuration, separating that contrast from the interface changes.

\section{Experiments}
\label{sec:exp}

\begin{table*}[t]
  \centering
  \begin{minipage}[t]{0.325\linewidth}
  \centering
  \scriptsize
  \setlength{\tabcolsep}{1.6pt}
  \begin{tabular}[t]{@{}lcccc@{}}
    \multicolumn{5}{c}{\textbf{(a) R2R-CE rand100}} \\
    \toprule
    Method & SR$\uparrow$ & SPL$\uparrow$ & NE$\downarrow$ & OSR$\uparrow$ \\
    \midrule
    \multicolumn{5}{@{}l}{\emph{Agent harness}} \\
    InstructNav~\cite{long2024instructnav} & 31.0 & 24.0 & 6.89 & 47.0 \\
    Uni-LaViRA~\cite{ding2026unilavira} (gpt-5.5) & 42.0 & 25.7 & 6.11 & 58.0 \\
    EvoNav~\cite{dai2026evonav} (gemini-2.5-pro) & 43.0 & 37.8 & 5.04 & 51.0 \\
    SmartWay~\cite{shi2025smartway} (gpt-5.5) & 44.0 & 35.0 & 5.16 & 60.0 \\
    mini-swe~\cite{yang2024sweagent} (gpt-5.5) & 52.0 & 44.2 & 7.29 & 57.0 \\
    AgenticNav~\cite{li2026agenticnav} (gpt-5.5) & 55.0 & 48.4 & 5.19 & 65.0 \\
    HarnessVLN~\cite{chen2026harnessvln} (gpt-5.5) & 58.0 & 35.8 & 4.24 & 77.0 \\
    NavGPT-3~\cite{zhou2026navgpt3}$^\ast$ (gpt-6-astra) & \underline{83.0} & \underline{69.0} & \underline{2.55} & \underline{87.0} \\
    TERN (gpt-6.1-sol) & \textbf{87.0} & \textbf{74.1} & \textbf{2.32} & \textbf{89.0} \\
    \bottomrule
  \end{tabular}
  \end{minipage}\hfill
  \begin{minipage}[t]{0.325\linewidth}
  \centering
  \scriptsize
  \setlength{\tabcolsep}{1.6pt}
  \begin{tabular}[t]{@{}lcccc@{}}
    \multicolumn{5}{c}{\textbf{(b) R2R-CE val-unseen}} \\
    \toprule
    Method & SR$\uparrow$ & SPL$\uparrow$ & NE$\downarrow$ & OSR$\uparrow$ \\
    \midrule
    \multicolumn{5}{@{}l}{\emph{Agent harness}} \\
    HarnessVLN~\cite{chen2026harnessvln} (gpt-5.5) & 59.6 & 43.6 & 4.08 & 70.7 \\
    NavGPT-3~\cite{zhou2026navgpt3}$^\dagger$ (gpt-6-astra) & \underline{81.5} & 70.4 & \underline{2.18} & \underline{87.0} \\
    TERN (gpt-6.1-sol) & \textbf{87.8} & \underline{72.1} & \textbf{1.97} & \textbf{90.8} \\
    \midrule
    \multicolumn{5}{@{}l}{\emph{Trained policy}} \\
    AstraNav-World~\cite{chen2025astranavworld} & 67.9 & 65.4 & 3.86 & 73.9 \\
    OmniNav~\cite{xue2025omninav} & 69.5 & 66.1 & 3.74 & 74.6 \\
    Qwen-RobotNav~\cite{qwenrobotnav2026} & 72.1 & 66.6 & 3.53 & 78.5 \\
    NavGPT VLA~\cite{zhou2026navgpt3} & 76.9 & 70.6 & 2.97 & 82.5 \\
    Robostral Navigate~\cite{mistral2026robostral} & 77.4 & \textbf{74.2} & 3.20 & 81.3 \\
    \bottomrule
  \end{tabular}
  \end{minipage}\hfill
  \begin{minipage}[t]{0.325\linewidth}
  \centering
  \scriptsize
  \setlength{\tabcolsep}{1.6pt}
  \begin{tabular}[t]{@{}lcccc@{}}
    \multicolumn{5}{c}{\textbf{(c) RxR-CE val-unseen}} \\
    \toprule
    Method & SR$\uparrow$ & SPL$\uparrow$ & nDTW$\uparrow$ & NE$\downarrow$ \\
    \midrule
    \multicolumn{5}{@{}l}{\emph{Agent harness}} \\
    HarnessVLN~\cite{chen2026harnessvln} (gpt-5.5) & 51.4 & 38.1 & 55.6 & 6.50 \\
    NavGPT-3~\cite{zhou2026navgpt3}$^\dagger$ (gpt-6-astra) & \underline{90.4} & \textbf{74.3} & \textbf{78.5} & \underline{1.56} \\
    TERN (gpt-6.1-sol) & \textbf{93.9} & 69.2 & \underline{77.0} & \textbf{1.41} \\
    \midrule
    \multicolumn{5}{@{}l}{\emph{Trained policy}} \\
    AstraNav-World~\cite{chen2025astranavworld} & 72.9 & 61.5 & -- & 3.82 \\
    OmniNav~\cite{xue2025omninav} & 73.6 & 62.0 & -- & 3.77 \\
    Robostral Navigate~\cite{mistral2026robostral} & 75.1 & 68.7 & -- & 3.47 \\
    Qwen-RobotNav~\cite{qwenrobotnav2026} & 76.5 & 65.7 & 72.5 & 3.58 \\
    NavGPT VLA~\cite{zhou2026navgpt3} & 82.4 & \underline{70.6} & 76.7 & 2.65 \\
    \bottomrule
  \end{tabular}
  \end{minipage}
  \caption{\textbf{Trained policies and agent harnesses on R2R-CE and RxR-CE.}
(a)~R2R-CE rand100; (b)~full R2R-CE; (c)~full RxR-CE.
Each panel lists the highest-SR systems, sorted by SR, with equal panel heights.
$^\dagger$NavGPT-3 uses the 8B NavGPT VLA under a language-model planner~\cite{zhou2026navgpt3}.
$^\ast$NavGPT-3 without the VLA, retaining Map and Backtrack.
NavGPT VLA denotes the policy alone.
Trained-policy results are from~\cite{zhou2026navgpt3,chen2026harnessvln,qwenrobotnav2026}.
TERN uses the full interface and long prompt. Backbones, sensors, and runtimes vary.
Best and second-best values per panel are \textbf{bold} and \underline{underlined}.}
  \label{tab:systems}
\end{table*}
The experiments address three questions.
First, how does TERN compare with the two families of systems that dominate instruction-following navigation, trained navigation policies and agent harnesses (\cref{sec:main})?
Second, does the result depend on one model or harness (\cref{sec:models})?
Third, which parts of the interface produce the gain, and what do they cost in interactions and tokens (\cref{sec:ladder,sec:efficiency})?
We close with the failures that remain (\cref{sec:failure}) and with a deployment on a physical robot (\cref{sec:real}).
\subsection{Setup}
\label{sec:setup}

\noindent\textbf{Benchmarks.}
We evaluate instruction following on R2R-CE~\cite{krantz2020vlnce} and RxR-CE val-unseen, using the public instructions and the standard success criterion (stop within 3\,m of the goal).
On R2R-CE we report the full val-unseen split and the fixed 100-episode subset (rand100) that prior LLM-agent work evaluates on, which is the selection introduced by Open-Nav~\cite{qiao2025opennav} and used by MIP~\cite{zhou2026mip}.
All ablations use rand100, since each configuration requires a full run with a frontier model.
Systems evaluated on different splits are never ranked against each other.

\noindent\textbf{Compared systems.}
We group the baselines by who directs control, following the taxonomy of MIP~\cite{zhou2026mip}.
\emph{Trained policies} map observations to low-level actions, waypoints, or trajectories inside an external loop; this group includes end-to-end action models (NaVid~\cite{zhang2024navid}, Uni-NaVid~\cite{zhang2025uninavid}, StreamVLN~\cite{streamvln2026}), waypoint-based planners (ETPNav, BEVBert), and vision-language-action models (NavFoM, ABot-N0, OmniNav, AstraNav-World, Qwen-RobotNav~\cite{qwenrobotnav2026}, Robostral Navigate, and the NavGPT VLA).
\emph{Agent harnesses} let a general-purpose model decide which tool to call, when to observe, and when to stop (Open-Nav, InstructNav, SmartWay, AgenticNav~\cite{li2026agenticnav}, HarnessVLN~\cite{chen2026harnessvln}, mini-swe-agent~\cite{yang2024sweagent}).
NavGPT-3~\cite{zhou2026navgpt3} pairs such an agent with a trained VLA; we list it with the agents because the language model directs the loop, and mark its trained policy.

\noindent\textbf{Models and harnesses.}
Nothing is trained or fine-tuned.
The main model is gpt-6-astra, run in the Codex CLI at medium reasoning effort; the full-split and RxR-CE runs use gpt-6.1-sol.
\Cref{sec:models} adds other models and harnesses.

\noindent\textbf{Metrics.}
We report SR, SPL, NE (m), and OSR on R2R-CE, and SR, SPL, nDTW, and NE on RxR-CE; definitions, the OSR recomputation, and episode timeouts are given in the supplementary material.
Non-completing episodes count as unsuccessful.
For cost we report tool calls and input and output tokens per episode, where input tokens include cached reads.

\subsection{Comparison with trained policies and agent harnesses}
\label{sec:main}
\Cref{tab:systems} groups systems by who directs control.
Within each panel, the agent harnesses use a general-purpose model to call tools, while the trained policies are task-specific networks; NavGPT-3 sits in the agent group because its language model directs the loop.

On R2R-CE rand100, TERN reaches 90.0 SR, 75.5 SPL, and 1.80 NE.
The strongest agent harness in the table, NavGPT-3 without its VLA, reaches 83.0 SR and 2.55 NE, and the next training-free systems reach 58.0 SR (HarnessVLN) and 55.0 SR (AgenticNav).
On the full val-unseen split, TERN with gpt-6.1-sol reaches 87.8 SR and 1.97 NE, above NavGPT-3 with its trained VLA (81.5 SR, 2.18 NE) and above the best trained policy in the table (77.4 SR).
SPL on this split is 72.1, behind one trained policy (74.2).
On RxR-CE, TERN reaches 93.9 SR and 1.41 NE, the best of the table, while its SPL (69.2) and nDTW (77.0) are below NavGPT-3 (74.3 and 78.5).

These systems differ in where they place the boundary between the model and the executor.
The trained policies predict motion directly, and NavGPT-3 hands the VLA an instruction or the remaining part of one.
TERN hands the executor something closer to executable: a pixel the model can see, which depth and an occupancy costmap turn into a collision-free route that one call walks to the end.
The model keeps what only it can do, which is deciding what to approach and when to stop; it adds no trained policy and no visual expert models for detection, segmentation, or depth estimation.
AgenticNav also lets the model pick a pixel, but its paper describes converting it into a single straight motion after a safety check, without a route planner; a call therefore does not carry the agent around an obstacle, and its 55.0 SR on rand100 sits far from our 90.0.
\Cref{sec:ladder} isolates this execution choice within one model.

The table is system-level context, not a controlled comparison: backbones, sensors, and runtimes differ across rows, and HarnessVLN and NavGPT-3 add memory and recovery mechanisms that TERN does not have.

\subsection{Other models and harnesses}
\label{sec:models}
\Cref{tab:board} reports TERN with the full interface and the long prompt across models and harnesses.
Under the Codex CLI, SR is 90.0, 87.0, 84.0, and 77.0 for gpt-6-astra, gpt-6.1-sol, gpt-6.1-terra, and gpt-5.6-sol, with 9.9--10.5 calls per episode for the first three.
With mini-swe-agent, SR is 85.0 for gpt-6.1-sol, 79.0 for claude-opus-5, 78.0 for qwen3.8-max, and 76.0 for gpt-5.6-sol; it falls to 47.0 for qwen3.5-plus.
The same model differs by harness: gpt-6.1-sol reaches 87.0 SR under the Codex CLI and 85.0 under mini-swe-agent, and gpt-5.6-sol reaches 77.0 and 76.0.
Across the 12 pairings in the table SR ranges from 47.0 to 90.0, so model choice still matters, while the interface works with every harness we ran.

\begin{table}[t]
  \centering
  \small
  \setlength{\tabcolsep}{3pt}
  \begin{tabular}{@{}llrrrr@{}}
    \toprule
    Harness & Model & SR$\uparrow$ & SPL$\uparrow$ & NE$\downarrow$ & OSR$\uparrow$ \\
    \midrule
    Codex CLI & gpt-6-astra & \textbf{90.0} & \textbf{75.5} & \textbf{1.80} & \textbf{93.0} \\
              & gpt-6.1-sol & \underline{87.0} & \underline{74.1} & 2.32 & \underline{89.0} \\
              & gpt-6.1-terra & 84.0 & 66.2 & 2.28 & 86.0 \\
              & gpt-5.6-sol & 77.0 & 60.3 & 3.28 & 77.0 \\
    \midrule
    mini-swe-agent & gpt-6.1-sol & 85.0 & 69.1 & \underline{2.03} & 85.0 \\
                   & claude-opus-5 & 79.0 & 56.6 & 3.27 & 80.0 \\
                   & qwen3.8-max & 78.0 & 60.1 & 3.72 & 85.0 \\
                   & gpt-5.6-sol & 76.0 & 61.8 & 3.82 & 76.0 \\
                   & qwen3.7-plus & 62.0 & 43.3 & 4.11 & 73.0 \\
                   & qwen3.6-plus & 57.0 & 39.5 & 5.15 & 69.0 \\
                   & qwen3.5-plus & 47.0 & 28.2 & 5.34 & 69.0 \\
    \midrule
    Claude SDK & claude-opus-5 & 72.0 & 52.2 & 3.29 & 85.0 \\
    \bottomrule
  \end{tabular}
  \caption{\textbf{TERN across models and harnesses} (R2R-CE rand100, full interface, long prompt). Within each harness, rows are sorted by SR. Best and second-best values across all rows are \textbf{bold} and \underline{underlined}.}
  \label{tab:board}
\end{table}

\subsection{Which interface components matter?}
\label{sec:ladder}
\label{sec:paired}
\Cref{tab:ladder} adds interface components cumulatively with gpt-6-astra under the short-prompt protocol, followed by a separate prompt comparison.
The first row is the minimal sensing and action specification of MIP~\cite{zhou2026mip}: one front camera and discrete steps.
Across the short-prompt ladder, SR increases from 77.0 to 88.0 and SPL from 65.9 to 73.2, while calls decrease from 26.3 to 10.1.

\emph{Pose feedback.}
Exposing robot pose to the agent, without map-based planning, yields 73.0 SR with 26.4 calls per episode.
This configuration provides no observed improvement over the minimal interface; subsequent geometric tools use this state for mapping and target-directed execution.

\emph{Four cameras.}
The four-view configuration reaches 84.0 SR with 15.5 calls and 474k input tokens per episode, compared with 77.0 SR, 26.3 calls, and 697k tokens for the minimal interface.
Acquiring the surroundings in one call combines wider coverage with fewer observation interactions.

\emph{Depth query and costmap.}
With \texttt{pixel\_depth}, SR is 82.0 and calls rise from 15.5 to 16.7 while input tokens fall from 474k to 404k.
Adding \texttt{map} gives 85.0 SR and 17.6 calls, with input tokens rising to 449k.
These two steps supply the geometric information that pixel-goal execution then uses.

\emph{Pixel-goal execution.}
This step changes who moves the robot.
SR is 88.0 against 85.0, while calls fall from 17.6 to 10.1 ($-43\%$) and input tokens from 449k to 396k ($-12\%$); SPL moves from 75.5 to 73.2.
This reduction comes from delegating target-directed motion to the geometric executor.

\emph{Hand-written rules.}
The long prompt gives 90.0 SR against 88.0 for the short prompt at the full interface.
The difference is three improvements and one regression, so the short prompt already captures the main benefit.

Over the whole ladder with the short prompt, SR rises from 77.0 to 88.0, calls fall from 26.3 to 10.1 ($-62\%$), input tokens from 697k to 396k ($-43\%$), and output tokens from 1{,}295 to 699 ($-46\%$).
With the long prompt, the full interface reaches 90.0 SR with 9.9 calls, 374k input tokens, and 722 output tokens per episode.

\emph{Matched episodes.}
Comparing the same episodes under the two interfaces, the full short-prompt interface succeeds on 15 previously unsuccessful episodes and fails on four previously successful ones, and it saves 16.21 calls per episode on average; the statistical tests are in the supplementary material.

\begin{table*}[t]
  \centering
  \small
  \setlength{\tabcolsep}{3pt}
  \begin{tabular}{@{}lcccccccccrr@{}}
    \toprule
    Configuration & Views & Pose & Depth & Prompt & SR$\uparrow$ & SPL$\uparrow$ & NE$\downarrow$ & OSR$\uparrow$ & Calls$\downarrow$ & In (k)$\downarrow$ & Out$\downarrow$ \\
    \midrule
    observe + step & 1 & -- & -- & short & 77.0 & 65.9 & 2.82 & 78.0 & 26.3 & 697 & 1{,}295 \\
    + pose feedback & 1 & \checkmark & -- & short & 73.0 & 62.5 & 3.15 & 81.0 & 26.4 & 691 & 1{,}228 \\
    + four views & 4 & \checkmark & -- & short & 84.0 & \underline{74.7} & 2.51 & 85.0 & 15.5 & 474 & 861 \\
    + depth query & 4 & \checkmark & \checkmark & short & 82.0 & 72.4 & 2.63 & 85.0 & 16.7 & 404 & 929 \\
    + costmap & 4 & \checkmark & \checkmark & short & 85.0 & \textbf{75.5} & 2.69 & 88.0 & 17.6 & 449 & 963 \\
    + pixel goal (full) & 4 & \checkmark & \checkmark & short & \underline{88.0} & 73.2 & \underline{1.88} & \underline{90.0} & \underline{10.1} & \underline{396} & \textbf{699} \\
    Full + navigation advice & 4 & \checkmark & \checkmark & long & \textbf{90.0} & \textbf{75.5} & \textbf{1.80} & \textbf{93.0} & \textbf{9.9} & \textbf{374} & \underline{722} \\
    \bottomrule
  \end{tabular}
  \caption{\textbf{TERN interface configurations, navigation performance, and interaction cost.} Results use gpt-6-astra with the Codex CLI on R2R-CE rand100 (100 episodes per row). Configurations add capabilities cumulatively; the final row uses the full interface with navigation advice. ``Depth'' denotes access for depth queries or pixel-goal execution, which also uses the scene navigation mesh. The \texttt{map} tool is registered for all four-view configurations but described and used only from the costmap row onward (\cref{sec:ladder_def}). Calls are tool calls per episode. In (k) and Out denote input tokens (thousands) and output tokens per episode; In includes cached reads. Best and second-best values are \textbf{bold} and \underline{underlined}; ties share a rank.}
  \label{tab:ladder}
\end{table*}

\subsection{Interaction cost and path efficiency}
\label{sec:efficiency}
Tool calls measure environment interactions, while tokens measure reported model usage. Neither directly measures physical motion, since \texttt{step} and \texttt{goto\_pixel} may execute multiple movements per call.

Under the short prompt, the full interface reduces tool calls by 62\%, input tokens by 43\%, and output tokens by 46\% relative to the minimal configuration. Pixel-goal execution alone reduces calls by 43\% but input tokens by only 12\%. Because input totals include cached reads, these reductions do not directly represent billing savings. We omit wall-clock comparisons because gateway load and model latency vary.

Path efficiency changes differently. Pixel-goal execution increases SR from 85.0 to 88.0 but decreases SPL from 75.5 to 73.2. Among the 82 episodes successful under both configurations, mean SPL decreases from 88.9 to 84.4, whereas mean path length changes only from 10.59 to 10.42\,m. Since SPL is a success-weighted path ratio, it need not track mean path length. Thus, the full interface reduces model interactions while maintaining comparable path lengths on matched successes. In the example in \cref{fig:overview}, success requires 32 calls with the minimal interface but only eight with the full interface.
\begin{figure*}[t]
  \centering
  \includegraphics[width=\linewidth]{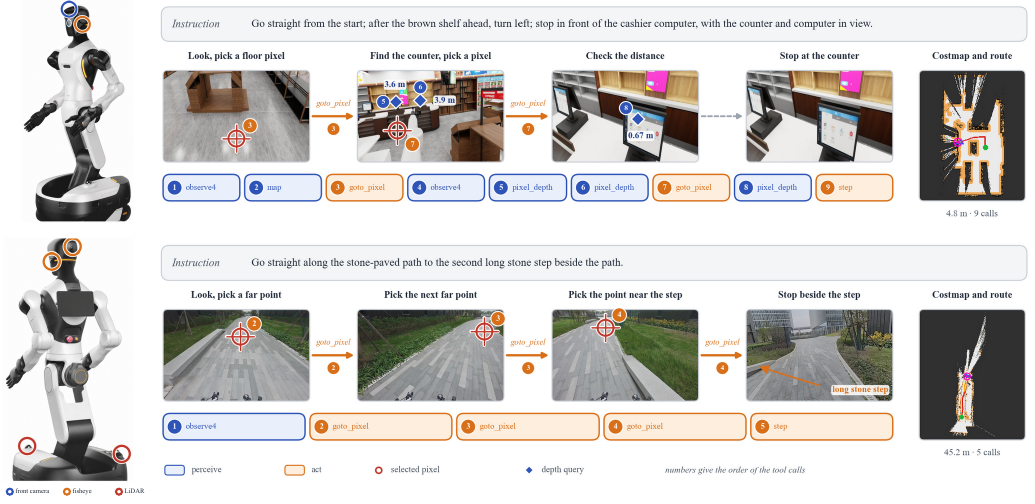}
  \caption{\textbf{Example episodes in simulation and on the physical robot.}
(a) Retail store in Genie Sim, using qwen3.8-max with mini-swe-agent. Two parallel depth queries yield nine calls in eight turns.
(b) Outdoor path on the physical robot, using gpt-6.1-terra with the Codex CLI.
Both use the full interface and long prompt; instructions are translated from Chinese.
Calls are numbered chronologically beneath their source frames (blue: perception; orange: action).
Matching numbers mark selected pixels (red circles: \texttt{goto\_pixel}; blue diamonds: \texttt{pixel\_depth}, with measured distances).
Orange arrows denote complete routes executed by individual calls.
The final frame shows the left-camera view at STOP; the costmap shows the executed route from the green start marker.}
  \label{fig:real_sim}
\end{figure*}

\subsection{What remains after geometric execution?}
\label{sec:failure}

We analyze the 224 failures among 1{,}839 R2R-CE val-unseen episodes with gpt-6.1-sol using the full interface and long prompt. All failures end with a model-issued STOP. A language model assigns one primary cause to each failure based on the interaction trace and final goal distance, without verifying the rendered views; the resulting labels are therefore approximate (supplementary material).

The largest category is selecting the wrong instance of an instruction-matching landmark: 55.4\% (124 episodes), with a median goal distance of 8.9\,m. Another 27.2\% (61) stop just outside the success region, 3.0--4.5\,m from the goal. Wrong branches or rooms account for 9.4\% (21), while execution problems, including blocked routes and incomplete stair crossings, account for 4.5\% (10). The remaining eight failures involve ambiguous instructions, early stopping, or unclassified causes. Among the 261 episodes with a start--goal height difference exceeding 1\,m, 22 fail (8.4\%, compared with 12.2\% overall).

On rand100, all 10 failures with gpt-6-astra using the full interface and long prompt likewise end with STOP and a claim of arrival. The final goal distance exceeds 11\,m in five cases, is 5.6--5.9\,m in two, and is 3.1--3.9\,m in three. All ten episodes include a \texttt{pixel\_depth} call; eight issue it immediately before STOP, as do 78 of the 90 successful episodes. Thus, a local distance check does not establish that the selected landmark is the instructed endpoint. These traces suggest that landmark identification and stopping remain the main challenges after geometric execution.

\subsection{Deployment on the real-robot platform}
\label{sec:real}
We deploy TERN on a Genie G02 wheeled robot equipped with two Livox Mid-360 LiDARs mounted at the front and rear of the chassis.
LIO provides pose estimates and online mapping; LiDAR points projected into the camera images supply pixel-depth queries, and A$^*$ plans motion on the resulting online costmap.

\Cref{fig:real_sim} shows two illustrative episodes: a retail-store scene in Genie Sim~\cite{yin2026geniesim30} and an outdoor path on the physical robot. Both use Chinese instructions, the full interface, and the long benchmark prompt without scene-specific adaptation.

In the simulated retail store, qwen3.8-max under mini-swe-agent looks in four directions, picks a floor pixel ahead, notices the cashier counter in the left view, measures its distance, and picks a second pixel in front of it; each \texttt{goto\_pixel} call walks the whole route to the selected point.
The episode uses nine tool calls in eight turns and 4.8\,m of walking, and ends with the counter and computer in view, 0.67\,m from the monitor.

On the physical robot, gpt-6.1-terra under the Codex CLI looks around once and then selects three far points along a stone-paved path, one \texttt{goto\_pixel} call each; it stops beside the second long stone step after five tool calls and 45.2\,m of walking, and the run is recorded as successful. On the physical robot the four-camera observation is returned by default with the result of every \texttt{goto\_pixel} call, so the model receives fresh views after each move without asking; only the first view is requested explicitly, and the run therefore shows a single \texttt{observe4} call followed by \texttt{goto\_pixel} calls alone. In the simulator this default is off and the model requests \texttt{observe4} itself.

\subsection{Limitations}
\label{sec:limits}
Simulated runs use pose, depth, and the scene navigation mesh to plan routes; on a robot the same interface plans on an online costmap, and its robustness to sensing and execution error remains to be measured at scale.
The model still decides what to approach and when to stop, so reaching a selected pixel does not guarantee reaching the intended destination.
We evaluate instruction following only; object-goal navigation and embodied question answering are outside this paper.
Comparisons with trained policies are system-level, and a controlled comparison of execution schemes (waypoint, instruction, or low-level action outputs under a fixed model) is left to future work.

\section{Conclusion}
\label{sec:conclusion}

We introduced TERN, a training-free navigation system guided by a simple design principle: reserve semantic decisions for the VLM and delegate target-directed motion to geometric tools. Multi-view observations provide surrounding context in a single interaction, while pixel-goal control lets the model express local navigation intent as a visible target. This division preserves agent control over sensing, target selection, and stopping while reducing repeated reasoning over low-level motion.
TERN achieves 87.8\% and 93.9\% success on the full R2R-CE and RxR-CE val-unseen splits, respectively. With the model and harness held fixed on rand100, the full interface raises success from 77\% to 88\% while reducing tool calls by 62\% and input tokens by 43\% under a common short-prompt protocol. These results highlight sensing and execution granularity as effective design choices for improving both navigation success and interaction efficiency.

Future work will evaluate robustness to sensing and execution errors at scale, compare execution schemes under a fixed model, and extend the interface to broader embodied tasks.

\clearpage
\newpage

\section*{LLM Usage Statement}

In preparing the manuscript, the authors used large language models (OpenAI GPT and Anthropic Claude models) for writing assistance and text editing, organizing related work, formatting citations, writing and refining analysis and plotting code, and editing figures. The research ideas, the system design, the experimental protocol, and the conclusions are the authors' own. The authors take full responsibility for all content of this submission.

{
    \small
    \bibliographystyle{ieeenat_fullname}
    \bibliography{main,refs}
}

\clearpage
\setcounter{page}{1}
\maketitlesupplementary
\raggedbottom
\setcounter{section}{0}\setcounter{subsection}{0}\setcounter{subsubsection}{0}
\setcounter{table}{0}\setcounter{figure}{0}
\renewcommand{\thetable}{S\arabic{table}}
\renewcommand{\thefigure}{S\arabic{figure}}
\renewcommand{\theHsection}{S\arabic{section}}
\renewcommand{\theHtable}{S\arabic{table}}
\renewcommand{\theHfigure}{S\arabic{figure}}

\newcommand{\promptbox}[2]{%
  \par\medskip\noindent
  \begin{minipage}{\linewidth}
    \fcolorbox{black!35}{black!4}{\parbox{\dimexpr\linewidth-2\fboxsep-2\fboxrule\relax}{\small\bfseries #1}}\\[-\fboxrule]
    \fcolorbox{black!35}{white}{\parbox{\dimexpr\linewidth-2\fboxsep-2\fboxrule\relax}{{\scriptsize\raggedright\ttfamily #2}}}
  \end{minipage}\par\medskip}

\section{Implementation Details}
\label{sec:supp_impl}

\subsection{Evaluation Protocol}
\label{sec:supp_protocol}
Habitat-Sim 0.3.3~\cite{savva2019habitat} on Matterport3D scenes~\cite{chang2017matterport3d} with 512$\times$512 RGB; at most 500 movement actions and, for harnesses that expose a cap, 200 model turns per episode.
Non-completing episodes count as unsuccessful, and NE is averaged over the episodes that produced a final measurement.
Navigation error (NE) is the final geodesic distance to the goal in meters. Success rate (SR) is the fraction of episodes that end successfully within the 3\,m goal radius. SPL weights each success by the ratio of shortest-path length to the greater of shortest-path length and traveled distance. Oracle success rate (OSR) measures whether any evaluated pose along the trajectory reaches the goal radius. On RxR-CE, normalized dynamic time warping (nDTW) measures alignment between the executed and reference paths. We report SR, SPL, OSR, and nDTW on a 0--100 scale.

A tool invocation counts once regardless of how many images it returns or how far the executor moves. Input tokens include cached reads. We average calls and token usage per episode.
OSR is recomputed from the robot poses logged in the tool results, at every step and at the frames returned along each \texttt{goto\_pixel} route; these values replace the original evaluator's OSR throughout.
The short-prompt runs have a 14{,}400\,s episode timeout and the full-interface long-prompt run a 43{,}200\,s timeout; every episode of that run finishes within 1{,}796\,s.

\subsection{Models and Harnesses}
\label{sec:supp_models}
The controlled interface comparison uses gpt-6-astra through the Codex CLI at the default reasoning effort. The full R2R-CE and RxR-CE val-unseen results use gpt-6.1-sol. For the model and harness comparison, each row identifies the model together with the harness that issued its tool calls.

\subsection{Tool Interface}
\label{sec:supp_tools}
The short prompt gives the route instruction, describes the tools for the current configuration, and specifies the movement budget and stopping rule. The long prompt adds advice on following landmarks in sequence, choosing tools, and taking shorter steps near the destination. Both prompts leave the choice of the next tool and the decision to stop to the model.

\noindent\textbf{Reading and acting on a view.} A call to \texttt{observe} returns the front image; \texttt{observe4} returns front, left, right, and rear images in one call. For a pixel query, $u$ and $v$ are the horizontal and vertical image coordinates in the selected camera view. Given the same selection, \texttt{pixel\_depth} returns depth and world coordinates without moving the agent, whereas \texttt{goto\_pixel} grounds the selection to a navigable target and executes the planned route. The model can also request the observed costmap with \texttt{map}, or issue discrete movements and STOP with \texttt{step}.

\noindent\textbf{Tool arguments.} Both prompts register the five tools below.
\begin{center}
\small
\begin{tabular}{@{}ll@{}}
\toprule
Tool & Arguments \\
\midrule
\texttt{observe4}, \texttt{map} & None \\
\texttt{step} & \texttt{actions}: array of integers \\
\texttt{pixel\_depth}, \texttt{goto\_pixel} & \texttt{u}, \texttt{v}: integers (required) \\
 & \texttt{view}: string (default: \texttt{ahead}) \\
\bottomrule
\end{tabular}
\end{center}
Image columns $u$ increase from the left and rows $v$ from the top. The four view labels are \texttt{ahead}, \texttt{right}, \texttt{behind}, and \texttt{left}. Both runs start with the same user message: \emph{Begin navigating. Call observe() first to see where you are.} The message uses the generic observation name; the registered observation tool in both runs is \texttt{observe4}.

\subsection{Episode List}
\label{sec:supp_episodes}
The 100 paired R2R-CE episodes are listed by Matterport3D scene and dataset episode ID.

{\small\raggedright
\noindent\texttt{2azQ1b91cZZ}: 11, 70, 116, 140, 166, 265, 330, 403, 513, 643, 721, 804, 810, 1087.\par
\noindent\texttt{8194nk5LbLH}: 1148.\par
\noindent\texttt{EU6Fwq7SyZv}: 321, 348, 461, 526, 620, 755, 765, 781.\par
\noindent\texttt{QUCTc6BB5sX}: 94, 150, 176, 190, 191, 423, 454, 568, 609, 677, 739, 842, 1061, 1106, 1139, 1142.\par
\noindent\texttt{TbHJrupSAjP}: 171, 181, 259, 275, 308, 338, 377, 411, 531, 698, 1077, 1284, 1307, 1406.\par
\noindent\texttt{X7HyMhZNoso}: 218, 226, 244, 371, 602, 748, 1092.\par
\noindent\texttt{Z6MFQCViBuw}: 207, 432, 469, 550, 559, 576, 586, 705, 824, 1133, 1301.\par
\noindent\texttt{oLBMNvg9in8}: 232, 479, 787.\par
\noindent\texttt{x8F5xyUWy9e}: 7, 187, 312, 1051, 1056, 1117.\par
\noindent\texttt{zsNo4HB9uLZ}: 13, 40, 42, 52, 156, 247, 362, 387, 439, 447, 516, 546, 655, 670, 715, 743, 821, 1071, 1084, 1085.\par
}

\onecolumn
\section{Prompts}
\label{sec:supp_prompts}
\label{sec:supp_prompt_text}
The two full-interface sessions for R2R-CE episode 7 use the same prefix and route instruction, followed by the short or long rules below.
\promptbox{Shared prefix (identical in both prompts)}{%
You are controlling a robot in a real indoor environment (a photorealistic 3D scan of a building). You interact through these tools:\par\smallskip
- observe4(): look through all FOUR cameras at once (ahead / right / behind / left, each a 512x512 RGB image, 90 degrees wide, together the full 360 degrees around you), plus your current gt\_pose. Pure read - costs no step and does not turn you. There is no single-camera observe4().\par\smallskip
- map(): a top-down bird's-eye COSTMAP of what your depth camera has seen (world-fixed, north up): light grey = floor you have confirmed is free, dark grey = not explored yet, orange = an obstacle's clearance ring, black = obstacle. Red line = the route you have walked (green dot = where you started), blue arrow = you and the way you face. Includes the image size and the pixel-\textgreater{}world mapping. Use it for orientation - which way you face, which rooms you have covered, which direction is still unexplored - NOT as a place to click: there is no goto(col,row) on this interface.\par\smallskip
- goto\_pixel(u, v): pick a point you can SEE in the latest camera image (u = column from the left, v = row from the top, both 0-511); the robot works out where that point is on the floor and WALKS THE WHOLE WAY THERE in this one call, along a collision-free path, returning camera frames with gt poses every ~0.5 m. This is your main way to travel.\par\smallskip
- pixel\_depth(u, v): the distance in metres to whatever is under pixel (u, v) of your current view, and whether that surface is floor, obstacle or ceiling. Pure read - spends no step.\par\smallskip
- step(actions): execute movement actions in order. 0 = STOP (permanently ends the episode — declares you have reached the goal), 1 = move forward 0.25 m, 2 = turn left 15 degrees, 3 = turn right 15 degrees, 4 = tilt the camera up 30 degrees, 5 = tilt the camera down 30 degrees (tilt changes the camera pitch only, not your position or heading).\par\smallskip
Your task is to follow this navigation instruction to its endpoint:\par\smallskip
"Go straight past the pool. Walk between the bar and chairs.  Stop when you get to the corner of the bar.  That's where you will wait."\par\smallskip
}
\promptbox{Short prompt: rules}{%
Rules:\par\smallskip
- Alternate observing and moving: look, decide where the instruction wants you to go next, move, look again.\par\smallskip
- You have a budget of 500 movement actions.\par\smallskip
- You succeed only if you issue action 0 (STOP) while within 3 meters of the instruction's endpoint. STOP is permanent — issue it only when you believe you are at the goal.\par\smallskip
- Tilt changes persist until you change them again; level the camera again before moving on, and check your camera pitch before interpreting a view.\par\smallskip
- Work autonomously until you stop; nobody can answer questions.\par\smallskip
}

\newpage
\promptbox{Long prompt: rules}{%
Rules:\par\smallskip
- YOU HAVE FOUR CAMERAS: ahead, right, behind, left. Each sees 90 degrees; together they cover the full 360 degrees around you. observe4() returns all four images in one call and costs no step, so you never need to turn on the spot to look around.\par\smallskip
- goto\_pixel(u, v, view="ahead|right|behind|left") and pixel\_depth(u, v, view=...) take the pixel of THAT camera's image. If the doorway you want is in the right image, call goto\_pixel(u, v, view="right") directly - no turning first. Every observe4() also feeds map(), so the map fills in from all four cameras.\par\smallskip
- Call map() when it changes a DECISION, not to re-confirm one you have already made. The five situations that justify it: (a) two goto\_pixel() calls in a row were blocked; (b) you have a candidate target but the instruction names more than one thing and you have not found the rest; (c) the frames after a walk do not match what you expected; (d) you need to retrace a route you already covered; (e) you have found a candidate TARGET OBJECT but suspect the instruction means a different one - for example you have reached the end of the kitchen and the sink you saw was on the way in. It costs no step. The blue arrow is you and the thick red line is everywhere you have been, so you can always retrace it. Do not call map() merely to check that a target you have already measured is still there. There is no goto(col,row) here: the map is a picture, the camera is where you act.\par\smallskip
- TRAVEL WITH goto\_pixel. Nearly every move should be one goto\_pixel call to the furthest floor point you can actually see and trust: the far end of the corridor, the doorway, the floor past the furniture. A pixel on a wall or furniture takes you to the free floor in front of it; a pixel on the ceiling is refused.\par\smallskip
- One goto\_pixel call is ONE decision, not one step: it walks the entire way for you and returns the frames along the route. Do not substitute a string of step() calls for it - that is what runs the clock out on long instructions. Use step(actions) only for what goto\_pixel cannot express: tilting the camera, or the last metre.\par\smallskip
- THE INSTRUCTION COMES FIRST; the map is only a way to find what it names. Walk toward an unexplored area ONLY while a landmark the instruction names is still unfound, and only in the direction that could contain it. An extra room you discover is not progress; it is distance you will have to walk back.\par\smallskip
- TWO KINDS OF LANDMARK, and walking past them calls for opposite reactions. (a) A ROUTE NODE is something you must physically pass through: a doorway, an opening, a corridor. These come IN ORDER - do not start looking for the third before you have gone through the second, and if you realise you walked past a doorway the instruction still needs, turn around and go back to it before you do anything else. But the order binds PASSAGES, not room names: a room name in the instruction is a description of where its door is, not a checkpoint to be verified. Once you have walked through a room, never go back to re-check it. If your position is getting closer to the room the instruction names last, you are on route - keep going and do not re-derive the room sequence. (b) A TARGET OBJECT is the thing you stop AT: the sink, the tub, the table. A building can hold more than one, and the first one you see is often not the one meant. When the instruction says "through", "past" or "continue" before naming it, the endpoint lies BEYOND the stretch you have already covered: keep walking in the direction the instruction describes and do not turn back to the first candidate you passed. Turning back is for route nodes, never for the first target object.\par\smallskip
- Use the map to choose the DIRECTION, the camera to choose the PIXEL: read the direction off the map, then observe4() and aim at the floor there.\par\smallskip
- When the instruction names places ("the kitchen", "past the dining table"), use the map to work out where they are relative to the rooms you have already walked through, and head there.\par\smallskip
- Once the endpoint is in sight, or you believe you are within about 2 m of it, stop travelling far. Close the last bit with one or two SMALL moves - a step([1]) (0.25 m forward) or a goto\_pixel aimed at the floor right in front of you - checking the returned frames each time, then STOP.\par\smallskip
- gt\_pose gives your position, heading\_deg, and a compass: "facing" names the direction in words (north / east / south / west and the diagonals) and "forward\_is" says which map axis walking forward moves you along. Trust the compass in gt\_pose instead of recomputing the angle yourself - the numbers are easy to get backwards, the words are not.\par\smallskip
- pixel\_depth(u, v) measures the distance in metres to whatever is under pixel (u, v) of your current view, and says whether it is floor, obstacle or ceiling. It spends no step. You succeed only within 3 m of the endpoint, so measure the landmark you think is the goal before you commit to stopping.\par\smallskip
- You have a budget of 500 movement actions (0.25 m of walking = 1 action; a turn or tilt = 1 action).\par\smallskip
- COMMIT TO STOP, BUT ONLY AT THE END. Issue action 0 (STOP) when you have done EVERYTHING the instruction lists, in order, and the last thing it names is within 3 m of you (pixel\_depth). Being within 3 m of something that looks like the target is not enough: first check that every earlier landmark is already BEHIND you - "past" and "through" mean you have gone beyond it, not that it is beside you - and that this is the instance the instruction means, not merely the first one you meet. If something the instruction still needs is ahead, keep going. Once all of that holds, STOP on the very next turn: do not tilt the camera to check, do not walk away and come back; further checking only runs out the clock.\par\smallskip
- You succeed only if you issue action 0 (STOP) while within 3 meters of the instruction's endpoint. STOP is permanent - issue it only when you believe you are at the goal.\par\smallskip
- Work autonomously until you stop; nobody can answer questions.\par\smallskip
}

\twocolumn[{
\begin{minipage}{\textwidth}
  \centering
  \scriptsize
  \setlength{\tabcolsep}{2.6pt}
  \renewcommand{\arraystretch}{0.94}
  \resizebox{\textwidth}{!}{%
  \begin{tabular}{@{}l c cccc cccc cccc cccc@{}}
    \toprule
     & & \multicolumn{4}{c}{Observation} & \multicolumn{4}{c}{R2R-CE rand100$^{\ast}$} & \multicolumn{4}{c}{R2R-CE val-unseen} & \multicolumn{4}{c}{RxR-CE val-unseen} \\
    \cmidrule(lr){3-6} \cmidrule(lr){7-10} \cmidrule(lr){11-14} \cmidrule(lr){15-18}
    Method & Trained & S.RGB & Pano. & Depth & Odom. & SR$\uparrow$ & SPL$\uparrow$ & NE$\downarrow$ & OSR$\uparrow$ & SR$\uparrow$ & SPL$\uparrow$ & NE$\downarrow$ & OSR$\uparrow$ & SR$\uparrow$ & SPL$\uparrow$ & nDTW$\uparrow$ & NE$\downarrow$ \\
    \midrule
    \multicolumn{18}{@{}l}{\emph{Trained policy or executor}}\\
    AstraNav-World~\cite{chen2025astranavworld} & \checkmark &  & \checkmark &  &  & -- & -- & -- & -- & 67.9 & 65.4 & 3.86 & 73.9 & 72.9 & 61.5 & -- & 3.82 \\
    OmniNav~\cite{xue2025omninav} & \checkmark & \checkmark &  &  &  & -- & -- & -- & -- & 69.5 & 66.1 & 3.74 & 74.6 & 73.6 & 62.0 & -- & 3.77 \\
    Qwen-RobotNav~\cite{qwenrobotnav2026} & \checkmark &  & \checkmark &  &  & -- & -- & -- & -- & 72.1 & 66.6 & 3.53 & 78.5 & 76.5 & 65.7 & 72.5 & 3.58 \\
    NavGPT VLA~\cite{zhou2026navgpt3} & \checkmark & \checkmark &  &  &  & -- & -- & -- & -- & 76.9 & 70.6 & 2.97 & 82.5 & 82.4 & \underline{70.6} & 76.7 & 2.65 \\
    Robostral Navigate~\cite{mistral2026robostral} & \checkmark & \checkmark &  &  &  & -- & -- & -- & -- & 77.4 & \textbf{74.2} & 3.20 & 81.3 & 75.1 & 68.7 & -- & 3.47 \\
    NavGPT-3$^{\dagger}$ + VLA (gpt-6-astra)~\cite{zhou2026navgpt3} & \checkmark &  & \checkmark &  & \checkmark & -- & -- & -- & -- & \underline{81.5} & 70.4 & \underline{2.18} & \underline{87.0} & \underline{90.4} & \textbf{74.3} & \textbf{78.5} & \underline{1.56} \\
    \multicolumn{18}{@{}l}{\emph{Zero-shot with a waypoint predictor}}\\
    EvoNav (gemini-2.5-pro)~\cite{dai2026evonav} & \checkmark &  & \checkmark & \checkmark &  & 43.0 & 37.8 & 5.04 & 51.0 & -- & -- & -- & -- & -- & -- & -- & -- \\
    SmartWay (gpt-5.5)~\cite{shi2025smartway} & \checkmark &  & \checkmark & \checkmark &  & 44.0 & 35.0 & 5.16 & 60.0 & -- & -- & -- & -- & -- & -- & -- & -- \\
    \multicolumn{18}{@{}l}{\emph{Agent harness (training-free)}}\\
    InstructNav~\cite{long2024instructnav} &  & \checkmark &  & \checkmark & \checkmark & 31.0 & 24.0 & 6.89 & 47.0 & -- & -- & -- & -- & -- & -- & -- & -- \\
    Uni-LaViRA (gpt-5.5)~\cite{ding2026unilavira} &  & \checkmark &  & \checkmark & \checkmark & 42.0 & 25.7 & 6.11 & 58.0 & -- & -- & -- & -- & -- & -- & -- & -- \\
    mini-swe (gpt-5.5)~\cite{yang2024sweagent} &  & \checkmark &  &  &  & 52.0 & 44.2 & 7.29 & 57.0 & -- & -- & -- & -- & -- & -- & -- & -- \\
    AgenticNav (gpt-5.5)~\cite{li2026agenticnav} &  &  & \checkmark & \checkmark & \checkmark & 55.0 & 48.4 & 5.19 & 65.0 & -- & -- & -- & -- & -- & -- & -- & -- \\
    HarnessVLN (gpt-5.5)~\cite{chen2026harnessvln} &  &  & \checkmark & \checkmark & \checkmark & 58.0 & 35.8 & 4.24 & 77.0 & 59.6 & 43.6 & 4.08 & 70.7 & 51.4 & 38.1 & 55.6 & 6.50 \\
    NavGPT-3$^{\ddagger}$ (gpt-6-astra)~\cite{zhou2026navgpt3} &  &  & \checkmark &  & \checkmark & \underline{83.0} & \underline{69.0} & \underline{2.55} & \textbf{87.0} & -- & -- & -- & -- & -- & -- & -- & -- \\
    \textbf{TERN} (gpt-6.1-sol) &  &  & \checkmark & \checkmark & \checkmark & \textbf{87.0} & \textbf{74.1} & \textbf{2.32} & \textbf{87.0} & \textbf{87.8} & \underline{72.1} & \textbf{1.97} & \textbf{90.8} & \textbf{93.9} & 69.2 & \underline{77.0} & \textbf{1.41} \\
    \bottomrule
    \end{tabular}}%
  \captionof{table}{\textbf{Systems on R2R-CE and RxR-CE val-unseen.} Rows are grouped by what is trained. \emph{Trained} marks systems that train a navigation policy or executor on task data; an unticked row is training-free. \emph{Observation} lists the inputs each method gives its model: monocular or multi-view RGB, panoramic RGB, depth, and odometry or pose. $^{\ast}$The rand100 column is the fixed 100-episode subset of Open-Nav~\cite{qiao2025opennav}, not the full split, and is not ranked against full-split numbers. $^{\ddagger}$NavGPT-3 without its VLA: keeps Map and Backtrack, drops the 8B policy. $^{\dagger}$The same planner with the VLA, reported on the full splits; NavGPT VLA is the policy alone. Trained-policy rows come from~\cite{zhou2026navgpt3,chen2026harnessvln,qwenrobotnav2026}. TERN uses the full interface and long prompt. Backbones and runtimes differ across systems. Best and second-best values within each column are \textbf{bold} and \underline{underlined}.}
  \label{tab:supp_systems}
\end{minipage}\medskip
}]
\section{Simulation Results}
\label{sec:supp_sim}
\subsection{System Comparison with Observation Inputs}
\label{app:systems}

\Cref{tab:supp_systems} expands the system comparison of the main paper with the observation inputs each method gives its model and with a marker for whether a navigation policy is trained.

S.RGB is a single front-view camera and Pano.\ is a multi-view or panoramic camera set. Rows are grouped by what is trained and sorted within each group by increasing SR on the split where the system is reported; a dash means the system does not report that setting.

\newpage
\subsection{Paired Evidence for the Interface Gains}
\label{sec:supp_paired}
We match outcomes by episode ID and verify that the compared runs use the same scenes.
Relative to the minimal interface, the full short-prompt interface succeeds on 15 previously unsuccessful episodes and fails on four previously successful ones; an exact two-sided McNemar test gives $p=0.0192$ for this 77-to-88 contrast.
The depth-query, costmap, and pixel-goal transitions yield improvement/regression counts of 4/6, 4/1, and 6/3, with $p=0.754$, $0.375$, and $0.508$; the long-prompt contrast gives 3/1 ($p=0.625$).
These tests are exploratory and unadjusted for multiple comparisons, and they characterize this episode set rather than run-to-run variation.

For interaction cost, we bootstrap paired per-episode call differences with 10{,}000 resamples.
The full short-prompt interface saves 16.21 calls per episode relative to the minimal one (95\% percentile interval 13.41--19.38), and the pixel-goal step alone saves 7.54 (6.09--9.20).
The intervals resample episodes rather than scenes.

\clearpage
\subsection{Failure Analysis on R2R-CE}
\label{sec:supp_failures}
We analyse the 224 failures of gpt-6.1-sol (full interface, long prompt) over all 1{,}839 R2R-CE val-unseen episodes.
Every one ends with the model's own STOP; none exhausts the budget.
Each failure received one primary cause, assigned by reading the model's text, its tool calls, and the final distance to the goal, with the floor flags of the start and goal; the labels were assigned by a language model from the trace text and were not checked against the rendered views.
\Cref{tab:supp_failures} lists the categories.

\begin{center}
  \centering
  \small
  \setlength{\tabcolsep}{3pt}
  \begin{tabular*}{\linewidth}{@{\extracolsep{\fill}}p{0.51\linewidth}rrr@{}}
    \toprule
    Primary cause & Count & Share & NE (m) \\
    \midrule
    \raggedright Wrong instance of the right kind & 124 & 55.4\% & 8.9 \\
    \raggedright Near miss, 3.0--4.5\,m & 61 & 27.2\% & 3.4 \\
    \raggedright Wrong branch or room & 21 & 9.4\% & 22.8 \\
    \raggedright Execution (blocked route, unfinished stairs) & 10 & 4.5\% & 14.5 \\
    \raggedright Instruction with no unique endpoint & 5 & 2.2\% & 8.5 \\
    \raggedright Stopped early & 1 & 0.4\% & 16.0 \\
    \raggedright Cannot be classified & 2 & 0.9\% & 5.0 \\
    \bottomrule
  \end{tabular*}
  \captionof{table}{\textbf{Failure categories} (gpt-6.1-sol, R2R-CE val-unseen, 224 failures). NE is the median final distance to the goal in each category. A near miss is a stop 3.0--4.5\,m from the goal where the model reports arrival.}
  \label{tab:supp_failures}
\end{center}

The two episodes that could not be classified, 820 and 1113, end 4.77\,m and 5.23\,m from the goal, just beyond the near-miss range.
Both end with the model's own STOP, and the traces do not show whether it stopped at the wrong landmark or only a few meters short of the right one; in episode 1113 the model reports reaching the bottom of the first flight of stairs and moves only 0.2\,m over fourteen calls.
We leave them unclassified rather than assign them to either category.

Only 22 of the 261 episodes whose goal lies more than 1\,m above or below the start fail (8.4\%), against 12.2\% overall, and four failures end on a different floor from the goal.

\newpage
\subsection{Failure Analysis on RxR-CE}
\label{sec:supp_failures_rxr}
The same analysis covers the English split of RxR-CE val-unseen (3{,}570 episodes) with gpt-6.1-sol, the full interface, and the long prompt.
In total 218 of the 3{,}570 episodes fail (93.9\% success).
Each failure received one primary cause, assigned by a language model from the model's text, its tool calls, and the final distance to the goal, in the same way as for R2R-CE; the labels were not checked against the rendered views.
\Cref{tab:supp_failures_rxr} lists the categories.
Failures end at a median 6.4\,m from the goal for a wrong instance and 3.7\,m for a near miss, so, as on R2R-CE, most residual errors are semantic: the model stops at a plausible landmark that is not the instructed one.
Eight episodes end when the harness process exits with a gateway error after one to three calls, before the model issues a STOP; they are counted as failures.

\begin{center}
  \centering
  \small
  \setlength{\tabcolsep}{3pt}
  \begin{tabular*}{\linewidth}{@{\extracolsep{\fill}}p{0.51\linewidth}rrr@{}}
    \toprule
    Primary cause & Count & Share & NE (m) \\
    \midrule
    \raggedright Wrong instance of the right kind & 102 & 46.8\% & 6.4 \\
    \raggedright Near miss, 3.0--4.5\,m & 69 & 31.7\% & 3.7 \\
    \raggedright Wrong branch, room, or floor & 34 & 15.6\% & 20.7 \\
    \raggedright Harness failure before STOP & 8 & 3.7\% & 8.9 \\
    \raggedright Execution (blocked route, stuck) & 2 & 0.9\% & 14.9 \\
    \raggedright Instruction with no unique endpoint & 3 & 1.4\% & 8.0 \\
    \bottomrule
  \end{tabular*}
  \captionof{table}{\textbf{Failure categories} (gpt-6.1-sol, RxR-CE val-unseen, English split, 218 failures). NE is the median final distance to the goal in each category. A near miss is a stop 3.0--4.5\,m from the goal where the model reports arrival.}
  \label{tab:supp_failures_rxr}
\end{center}

\subsection{Simulation Episodes}
\label{sec:supp_sim_eps}
\Cref{fig:sim_extra1,fig:sim_extra2} show six complete episodes of the full interface with gpt-6.1-sol under the Codex CLI, three on R2R-CE val-unseen and three on RxR-CE val-unseen. All six succeed.
Each episode shows the instruction, the camera view in which the model selected a pixel, the tool calls in order, the costmap with the executed route, and the last message the model wrote.
The frames are taken from a rendered replay of each episode at the moment of the call, and the pixel coordinates are those of the logged tool call; the costmap is the map the replay produces at the end of the episode.
Where an episode makes more calls than fit in a figure, the frames show a subset of the picks, and the caption names them.
The RxR-CE instructions are long, and the figures show their opening sentences followed by an ellipsis.

\onecolumn
\begin{center}
\centering
  \includegraphics[width=\linewidth]{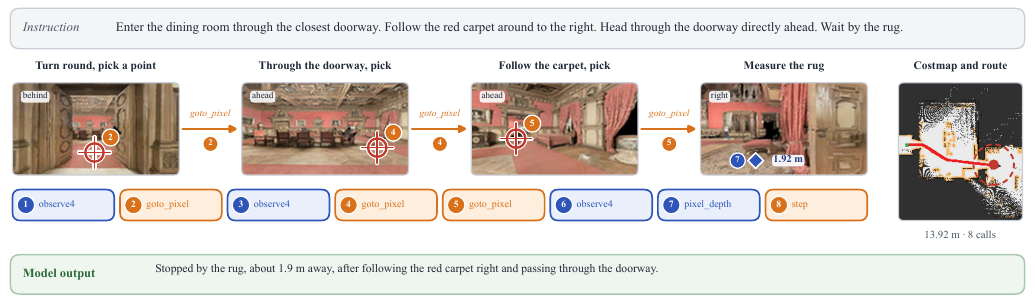}\\[4pt]
  \includegraphics[width=\linewidth]{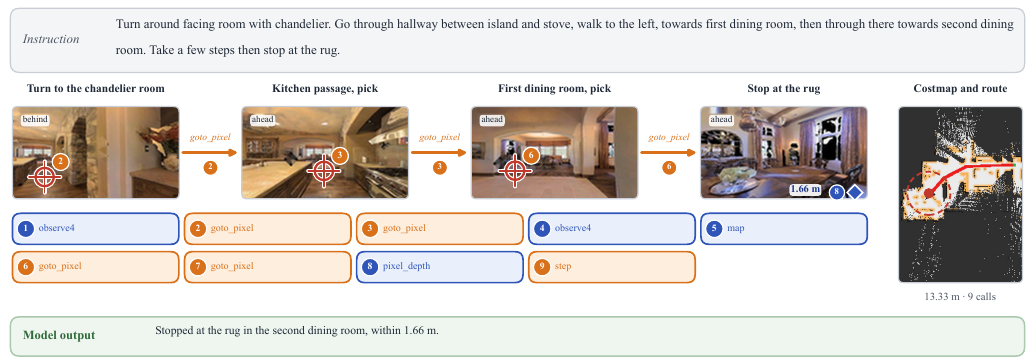}\\[4pt]
  \includegraphics[width=\linewidth]{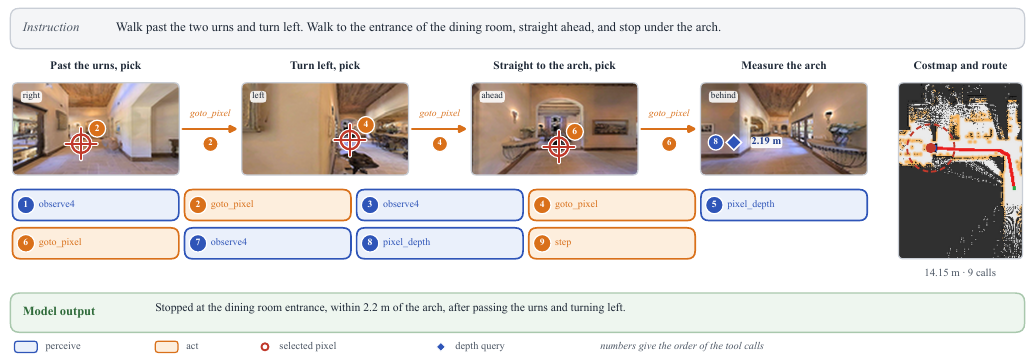}
  \captionof{figure}{\textbf{Simulation episodes on R2R-CE val-unseen} (gpt-6.1-sol, Codex CLI). (a)~Episode 1102: eight calls, 13.92\,m, stop 0.21\,m from the goal. (b)~Episode 1707: nine calls, 13.33\,m, stop 0.22\,m from the goal; the frames show calls 2, 3, 6, and the closing depth query, and call 7 is a second pick in the first dining room. (c)~Episode 579: nine calls, 14.15\,m, stop 0.27\,m from the goal; the frames show calls 2, 4, 6, and the closing depth query, and the depth query of call 5 (3.97\,m) is not drawn. Red circles mark the pixel selected for \texttt{goto\_pixel}, blue diamonds mark \texttt{pixel\_depth} queries with the returned distance, and the numbers give the order of the calls (blue: perceive, orange: act). The dashed red circle in the costmap is the 3\,m goal radius, and the green dot is the start.}
  \label{fig:sim_extra1}
\end{center}

\newpage
\begin{center}
\centering
  \includegraphics[width=\linewidth]{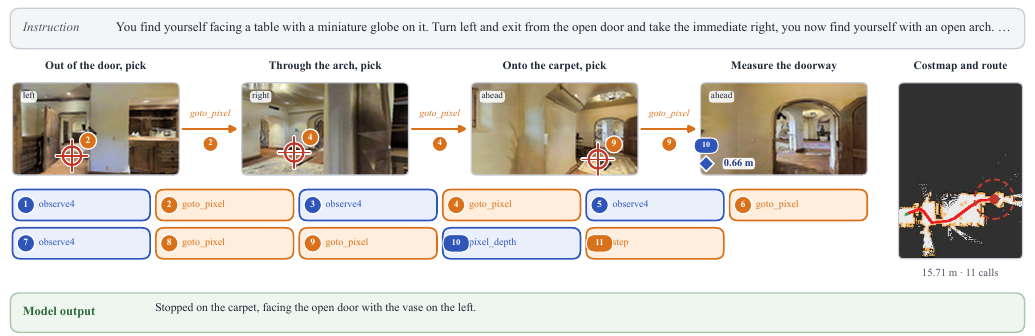}\\[4pt]
  \includegraphics[width=\linewidth]{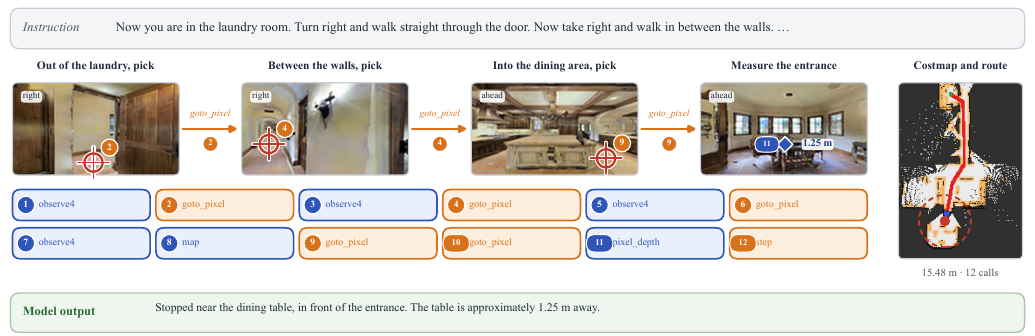}\\[4pt]
  \includegraphics[width=\linewidth]{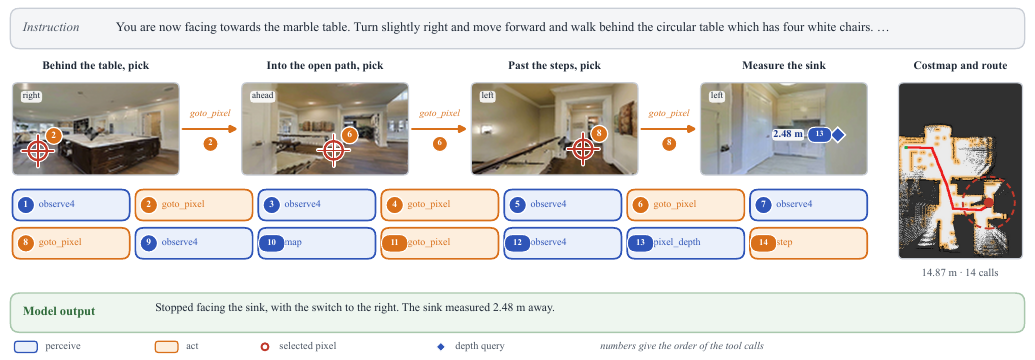}
  \captionof{figure}{\textbf{Simulation episodes on RxR-CE val-unseen} (gpt-6.1-sol, Codex CLI). The instructions are long, and the figures show their opening sentences. (a)~Episode 5666: eleven calls, 15.71\,m, stop 0.08\,m from the goal; the frames show calls 2, 4, 9, and the closing depth query, and calls 6 and 8 are further picks that are not drawn. (b)~Episode 8055: twelve calls, 15.48\,m, stop 0.65\,m from the goal; the frames show calls 2, 4, 9, and the closing depth query, and calls 6 and 10 are further picks that are not drawn. (c)~Episode 2810: fourteen calls, 14.87\,m, stop 0.30\,m from the goal; the frames show picks 2, 6, and 8 and the closing depth query (call 13), and picks 4 and 11 are not drawn. Symbols as in \cref{fig:sim_extra1}.}
  \label{fig:sim_extra2}
\end{center}

\newpage
\onecolumn
\begin{center}
\centering
  \includegraphics[width=\linewidth]{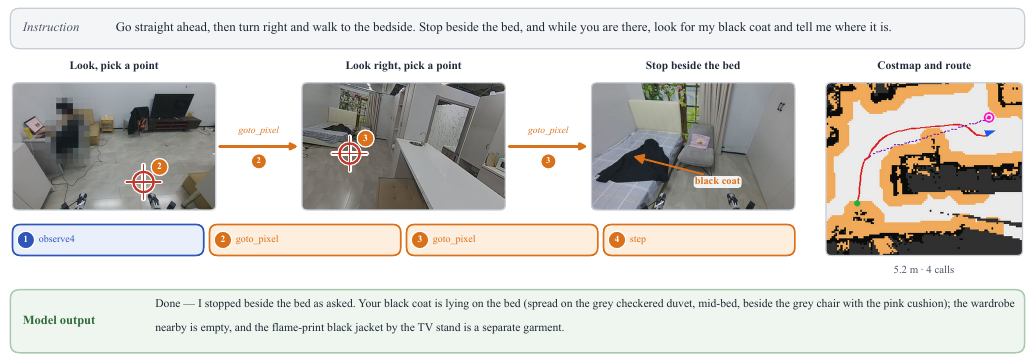}\\[4pt]
  \includegraphics[width=\linewidth]{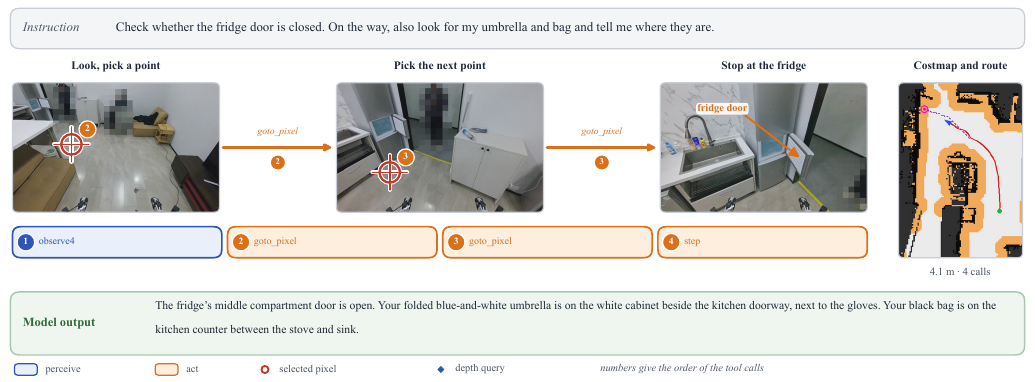}
  \captionof{figure}{\textbf{Additional physical-robot episodes} (Codex CLI). (a)~Looking for a coat beside a bed, qwen4-max: two \texttt{goto\_pixel} calls, the second selected in the right fisheye. (b)~Checking a fridge door and finding two items in a kitchen, gpt-6.1-sol: two \texttt{goto\_pixel} calls and a stop. Symbols as in \cref{fig:real_extra1}.}
  \label{fig:real_extra2}
\end{center}
\section{Physical-Robot Results}
\label{sec:supp_real}
\noindent\begin{minipage}[t]{0.48\textwidth}
\subsection{Outdoor Episode in the Main Paper}
\label{sec:supp_real_path}
The outdoor rollout illustrates what a tool call represents on the Genie G02. The model first requests four views with \texttt{observe4}. Calls two through four each select a visible target along the stone-paved path with \texttt{goto\_pixel}. For each selection, projected LiDAR points provide range, and A$^*$ plans on the online costmap built using LIO. Each move returns four fresh views from the new pose. After the third move, the model issues STOP through \texttt{step} beside the second long stone step. The five calls thus comprise one explicit observation, three target selections, and one stopping decision over a traveled distance of 45.2\,m.
\end{minipage}\hfill\begin{minipage}[t]{0.48\textwidth}
\subsection{Additional Physical-Robot Episodes}
\label{app:real}
\Cref{fig:real_extra1,fig:real_extra2} show five further complete episodes on the wheeled robot in indoor scenes, with the full tool interface under the Codex CLI.
Each episode shows the instruction, the camera frame before the calls it supports, the tool calls in order, the costmap with the executed route, and the last message the model wrote.
Several instructions also ask a question, such as whether a lamp is on or where an umbrella is, and the model answers it in that message.
People in the frames are blurred.
\end{minipage}\par

\newpage
\begin{center}
\centering
  \includegraphics[width=\linewidth]{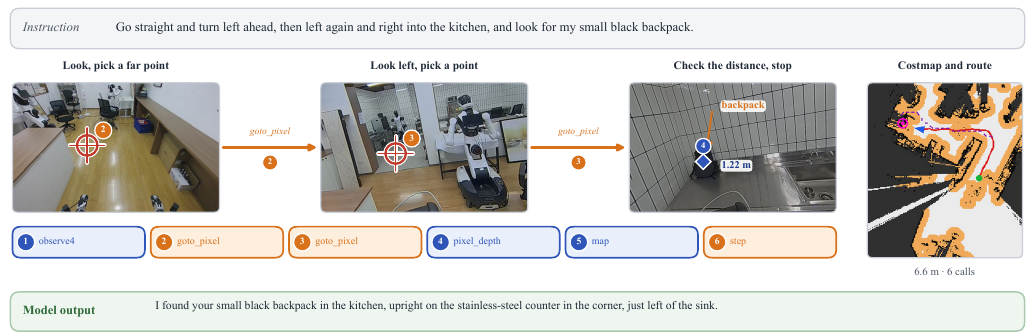}\\[4pt]
  \includegraphics[width=\linewidth]{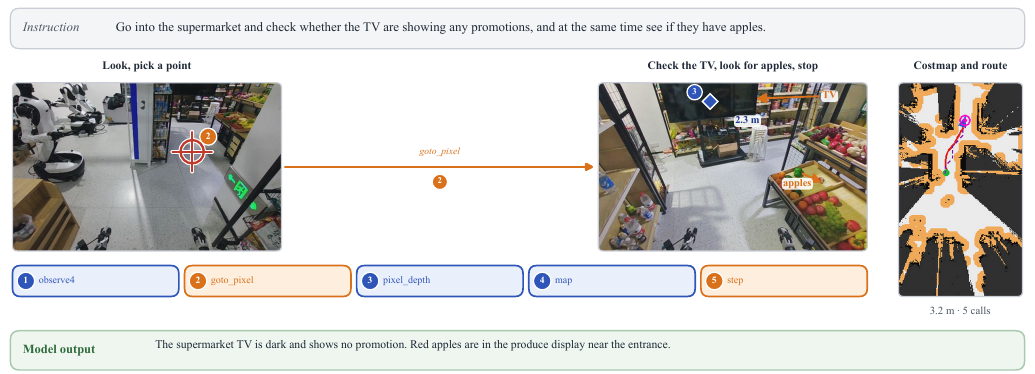}\\[4pt]
  \includegraphics[width=\linewidth]{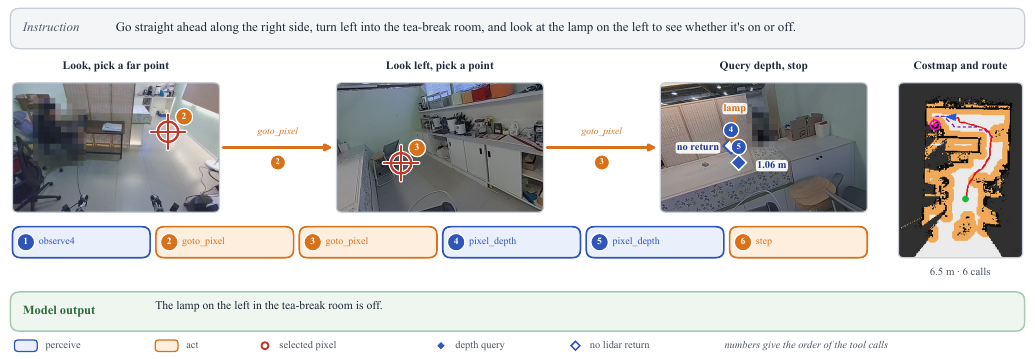}
  \captionof{figure}{\textbf{Additional physical-robot episodes, gpt-6.1-terra} (Codex CLI). (a)~Looking for a backpack in a kitchen: two \texttt{goto\_pixel} calls and one depth query on the backpack (1.22\,m). (b)~Checking a TV and looking for apples in a supermarket: one \texttt{goto\_pixel} call and one depth query on the TV (2.3\,m). (c)~Checking a lamp in a tea-break room: the first depth query finds no lidar return (open diamond) and the second returns 1.06\,m. Red circles mark the pixel selected for \texttt{goto\_pixel}, blue diamonds mark \texttt{pixel\_depth} queries with the returned distance, and the numbers give the order of the calls (blue: perceive, orange: act).}
  \label{fig:real_extra1}
\end{center}

\end{document}